\documentclass[conference]{IEEEtran}
\IEEEoverridecommandlockouts
\usepackage{cite}
\usepackage{amsmath,amssymb,amsfonts}
\usepackage{algorithmic}
\usepackage{graphicx}
\usepackage{textcomp}
\usepackage{xcolor}
\usepackage{tikz}
\usepackage{xspace}
\usetikzlibrary{arrows.meta,positioning,patterns,calc}
\def\BibTeX{{\rm B\kern-.05em{\sc i\kern-.025em b}\kern-.08em
    T\kern-.1667em\lower.7ex\hbox{E}\kern-.125emX}}
\renewcommand{\baselinestretch}{0.991}
\begin{document}

\definecolor{L}{HTML}{005030}
\newcommand{\SMCU}{{\color{L}\textbf{SMC-U}}\xspace}

\title{Dynamic Ergodic Sampling for Reconstructing Pollutant Plumes in Unknown Marine Currents%
\thanks{This work has been submitted to the IEEE for possible publication. Copyright may be transferred without notice, after which this version may no longer be accessible.}}

\author{\IEEEauthorblockN{Farhad Ibrahimzade, James Zhu, Pinhas Ben-Tzvi}
\IEEEauthorblockA{\textit{Department of Electrical and Computer Engineering, University of Miami}, Coral Gables, FL, USA\\
\texttt{fni9@miami.edu, jxz1636@miami.edu, pbentzvi@miami.edu}}}

\maketitle

\begin{abstract}
Monitoring pollution in large, dynamic aquatic environments, such as sewage spills in coastal waters, requires knowing where the pollutant will travel and how it will spread. 
This depends on the local currents that carry it, which are often unknown because ocean models are too coarse and fixed instruments are too sparse to resolve them. 
We present a method that allows an underwater robot to collect measurements in unknown currents to estimate the pollutant concentration now and 30 minutes ahead. 
The robot measures the local current velocity and the pollutant concentration at its position. 
Because releases occur at random times and entry points within a known source region, the robot must balance estimating the currents with mapping where new plumes may be. 
The robot maintains linear-Gaussian estimates of the currents and the release history, and values each potential measurement location by the expected decrease in the pollutant map's variance. 
A dynamic ergodic controller distributes the robot's measurements in proportion to that value. 
In 90 simulated missions, the error of the pollutant map was lower than with a boustrophedon path, and 20.6\% lower than with a greedy planner that used the same value. 
Pooled over three types of current, the method, which has no weight to tune, matched a baseline that weights the currents against the pollutant by a hand-tuned schedule.
\end{abstract}


\section{Introduction}\label{sec:intro}
Pollutants such as sewage harm coastal waters and must be monitored closely. 
This requires knowing where they are and where they are heading, and therefore the local currents that carry them. 
Ocean models, central to ocean forecasting, are generally coarse and are too slow to run at high resolution for real-time planning~\cite{mendes2026toward}. 
Fixed instruments are also too sparse to resolve local currents and are challenging to deploy, which motivates adaptive sampling with autonomous marine robots~\cite{leonard2007collective, lermusiaux2017optimal, mendes2026toward}.

\begin{figure}[t]
    \centering
    \includegraphics[width=\columnwidth]{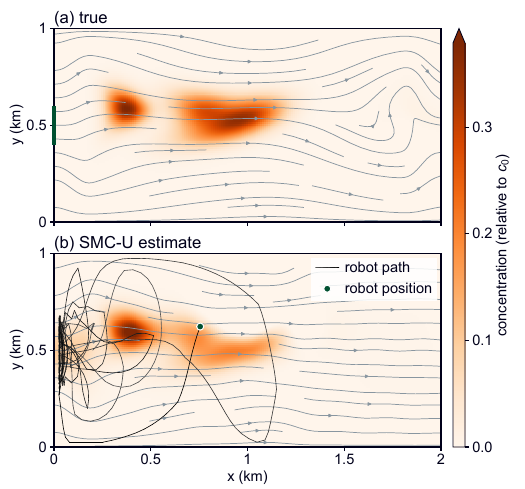}
    \caption{
    Simulated mission after 480 of 720 measurements ($t \approx 4$~h); water flows left to right, with walls at the top and bottom. 
    (a)~True pollutant concentration, with streamlines of the true currents; the green bar marks the source region. 
    (b)~\SMCU's estimates: the pollutant map and streamlines of the estimated mean currents, with the robot's path.
    Panel (b) shows negative estimates (23.6\% of its cells) as zero.
    }
    \label{fig:overview}
\end{figure}

Robots either obtain the currents from ocean-model forecasts~\cite{lermusiaux2017optimal, mendes2026toward} or learn unknown currents from their own measurements~\cite{li2024enkode, wiedemann2025physics, khodayimehr2023physics}, and estimators of the currents can encode physical constraints, such as volume conservation, in their prior~\cite{jidling2017linearly,berlinghieri2023gaussian}.
For online estimation, ergodic control distributes a robot's time over an area in proportion to a target distribution~\cite{mathew2011metrics}, which has been built from expected information~\cite{miller2016ergodic} and recomputed online from a belief over moving objects~\cite{mavrommati2018realtime}; ergodic search and coverage have also been extended to currents that are known or forecast~\cite{ivic2020search, lanca2025ergodic, hughes2026asymptotically}.
In these works, the map of the currents is either the end product or supplied by a model. 
However, a map of the currents does not by itself give a map of the pollutant.

Mobile sensors either trace a pollutant to its source by following the concentration~\cite{farrell2005chemical}, or fit their measurements to a dispersion model to infer the source~\cite{hutchinson2017review}. 
Model-based works estimate a few parameters of one steady or instantaneous release, or of several steady sources, with the currents given, computed beforehand, learned offline, or reduced to a uniform wind~\cite{hutchinson2018information, khodayimehr2019model, liu2024bayesian, dironco2020kalman, shaffer2026multirobot}. 
Closest to this paper, Shaffer et al.\ localize steady sources with a multi-robot team that measures only concentration and uses an offline-trained transport model; they do not map the currents and make no forecast~\cite{shaffer2026multirobot}. 
These works rarely estimate both the currents and the releases; here, the robot does both during one mission and values velocity and concentration measurements in one unit.

Informative path planning chooses measurement locations that most reduce the variance of an estimate. 
For a linear-Gaussian map with a fixed prior and noise model, the most informative path can be computed before the mission~\cite{atanasov2014information, low2009information, krause2007nonmyopic}, and adaptive sampling is beneficial mainly when model parameters are learned during the mission~\cite{krause2007nonmyopic,kemna2018pilot}. 
Paths planned in advance cannot respond to pollutant releases at unknown times; responding to them requires planning that adapts to new measurements. 
Measuring the currents can improve the pollutant forecast far downstream, where the currents carry the pollutant. 
Therefore, tracking pollutants requires both measuring where pollutants are at a given time and confidently predicting their future dynamics.
This balance is difficult to set a priori since the currents are unknown and the pollutant plumes vary over time.
This raises the question: \textit{how should a robot plan its measurements to balance estimating the currents and the pollutant releases over time, without hand-tuned weights?}

In this paper, a robot maps the currents from velocity measurements with a linear-Gaussian current estimator built on a stream function, a scalar field whose derivatives give the 2-D velocity, which makes every estimate of the currents conserve volume. 
From its concentration measurements, a release estimator infers how much pollutant was released in each 5-minute slot across the known source region, and estimates the concentration over the channel, which we call the pollutant map, now and 30 minutes ahead. 
Each release forms a plume: the pollutant concentration it produces, which the currents carry and diffusion spreads. 
An ergodic controller~\cite{mathew2011metrics, miller2016ergodic} distributes the robot's measurements in proportion to a target distribution built from both estimates (Fig.~\ref{fig:overview}). 
The target distribution is recomputed as measurements arrive, so the robot moves toward where plumes are predicted, rather than only reacting to detected plumes. 
We call the resulting planner \SMCU, for Spectral Multiscale Coverage~\cite{mathew2011metrics} on the Unified target. 
This paper contributes:
\begin{itemize}
  \item a unified target that values each location by the expected decrease in the pollutant map's variance, now and 30 minutes ahead, without hand-tuned weights; and
  \item an estimate of how much a velocity measurement would reduce the pollutant map's variance, used by a dynamic ergodic controller that collects informative measurements.
\end{itemize}

\section{Methods}\label{sec:method}
\subsection{Problem setup}\label{sec:setup}
We model the currents as steady, 2-D, and incompressible, in a channel of length $L_x$ and width $L_y$, with walls at $y = 0$ and $y = L_y$, and water entering at $x = 0$ and leaving at $x = L_x$ (Fig.~\ref{fig:overview}). 
Writing the velocity $\mathbf{u} = (u, v)$ in terms of a stream function $\psi$, $u = \partial\psi/\partial y$ and $v = -\partial\psi/\partial x$, conserves volume for any smooth $\psi$; the contours of $\psi$ are the streamlines. 
A Gaussian prior on $\psi$ therefore gives a Gaussian prior on $\mathbf{u}$ in which every draw (random sample) of the currents conserves volume~\cite{jidling2017linearly}. 
The concentration $c(\mathbf{x}, t)$, with $\mathbf{x} = (x, y)$, is advected by the currents and spreads with diffusivity $D$:
\begin{equation}
\frac{\partial c}{\partial t} + \nabla\cdot(\mathbf{u}\,c) = D\,\nabla^2 c.
\label{eq:transport}
\end{equation}
For fixed currents, \eqref{eq:transport} is linear in $c$.
We solve \eqref{eq:transport} with a finite-volume method~\cite{leveque2002finite}.

The currents are unknown, including $U_0$, the mean along-channel speed: the average of $u$ across the channel's width, which is the same at every $x$ because volume is conserved. 
The concentration is zero at $t = 0$; the pollutant enters at the inflow ($x = 0$) within a known source region $y \in [y_a, y_b]$, in releases whose start times follow a Poisson process of rate $\lambda$ and whose entry points are drawn uniformly from the source region. 
Each release lasts $T_p$ and enters with a Gaussian profile across the channel:
\begin{equation}
c(0, y, t) = c_0 \sum_{r} \mathbf{1}_r(t)\,
\exp\!\Big(-\frac{(y - y_r)^2}{2\sigma_y^2}\Big),
\label{eq:release}
\end{equation}
where $y_r$ and $t_r$ are the entry point and the start time of release $r$, $\sigma_y$ is the profile's standard deviation, $c_0$ its peak concentration, and $\mathbf{1}_r(t)$ is 1 for $t_r \le t < t_r + T_p$ and 0 otherwise. 
We call each term of the sum in \eqref{eq:release} a release, and the concentration $c_r(\mathbf{x}, t)$ that release $r$ alone produces, starting from zero concentration, its plume; by the linearity of \eqref{eq:transport}, $c = \sum_r c_r$. 
The robot knows $\lambda$, the source region, $T_p$, $\sigma_y$ and $c_0$, but not how many releases occur, when they start, or their entry points within the source region. 
The robot moves at speeds up to $V$, holds each heading for $\Delta t$, is not displaced by the currents, and measures the velocity and the concentration at its position every $\Delta t$:
\begin{equation}
\begin{aligned}
&\tilde{\mathbf{u}}_n = \mathbf{u}(\mathbf{p}_n) + \mathbf{e}_n, &&\mathbf{e}_n \sim \mathcal{N}(\mathbf{0}, \sigma_u^2 I),\\
&\tilde{c}_n = c(\mathbf{p}_n, t_n) + \varepsilon_n, &&\varepsilon_n \sim \mathcal{N}(0, \sigma_c^2),
\end{aligned}
\label{eq:measurements}
\end{equation}
where $\mathbf{p}_n$ is the robot's position at $t_n = n\,\Delta t$, $n = 0, \dots, N-1$, and the tilde marks a measured value. 
The robot's goal is to estimate the concentration at each time $t$ and at $t + T_f$ from the measurements up to $t$. 
We score the estimates by the error $E$:
\begin{equation}
\begin{aligned}
&\mathrm{RMSE}(t, \tau) = \Big(\frac{1}{|G|}\sum_{\mathbf{x} \in G}
\big(\hat{c}(\mathbf{x}, \tau \mid t) - c(\mathbf{x}, \tau)\big)^2\Big)^{1/2},\\
&E = \tfrac{1}{2}\big(\overline{\mathrm{RMSE}}_{\mathrm{now}} + \overline{\mathrm{RMSE}}_{\mathrm{fc}}\big),
\end{aligned}
\label{eq:score}
\end{equation}
where $\hat{c}(\mathbf{x}, \tau \mid t)$ is the estimate of $c$ at time $\tau$ from the measurements up to $t$; $G$ is the evaluation grid; and the bars denote averages of $\mathrm{RMSE}(t,t)$ and $\mathrm{RMSE}(t, t+T_f)$ over the checkpoints of Sec.~\ref{sec:results}. 
The currents are not scored, but the concentration estimate is computed under the estimated currents (Sec.~\ref{sec:relfilter}).

Both the current and release estimators below are linear-Gaussian: a Gaussian prior on an unknown vector $\boldsymbol{\theta}$ and measurements $\mathbf{d} = H\boldsymbol{\theta} + \mathbf{e}$, with $\mathbf{e} \sim \mathcal{N}(\mathbf{0}, R)$, give a Gaussian posterior with mean $\boldsymbol{\mu}$ and covariance $\Sigma$~\cite{bishop2006pattern}. 
Here $\mathbf{d}$ stacks the estimator's measurements (the velocity components for the current estimator, the concentrations for the release estimator), $H$ maps $\boldsymbol{\theta}$ to their noise-free values, and $R$ is their noise covariance. 
The key property is that $\Sigma$ depends on where and when the measurements are taken but not on their values. 
Our two estimators are coupled nonlinearly because the currents carry the pollutant, so the measured values do change the path (Sec.~\ref{sec:target}).
\subsection{Current estimator}\label{sec:curest}
To capture complex flow patterns, the current estimator uses a finite-basis form of the Gaussian stream-function prior of Sec.~\ref{sec:setup}: $\psi$ is $U_0 y$, the stream function of a uniform current along the channel, plus a sum of fixed sinusoidal modes with unknown amplitudes,
\begin{equation}
\psi(x, y) = U_0\, y + \sum_{i=1}^{264} A_i\, \psi_i(x, y),
\label{eq:basis}
\end{equation}
where each $\psi_i$ is $\sin(\alpha_m y)\cos(\beta_q x)$, with $q = 0, \dots, 16$, or $\sin(\alpha_m y)\sin(\beta_q x)$, with $q = 1, \dots, 16$; here $\alpha_m = m\pi/L_y$, $\beta_q = q\pi/L_x$ and $m = 1, \dots, 8$. 
The unknowns are $\boldsymbol{\theta} = (U_0, A_1, \dots, A_{264})$.
Each mode is zero on both walls, so $\psi$ equals $0$ on $y = 0$ and $U_0 L_y$ on $y = L_y$ for every $\boldsymbol{\theta}$: $v = -\partial\psi/\partial x = 0$ on the walls, so no water crosses them, and the modes carry no net flow, so $U_0$ is the mean along-channel speed of Sec.~\ref{sec:setup}.
Under the prior, $U_0$ and the $A_i$ are independent and Gaussian, and the variance of $A_i$ decreases with the mode's wavenumber $\kappa_i$:
\begin{equation}
\begin{aligned}
&U_0 \sim \mathcal{N}(\bar{U}_0, \sigma_0^2), \quad
A_i \sim \mathcal{N}\big(0,\, a^2 \kappa_i^{-2s}\big),\\
&\kappa_i = \sqrt{\alpha_m^2 + \beta_q^2},
\end{aligned}
\label{eq:prior}
\end{equation}
where $(m, q)$ are the indices of mode $i$; $s$ sets how fast this variance decreases with the wavenumber; and $a$ is set so that the squared speed of the current given by the sum in \eqref{eq:basis}, averaged over the channel, has prior expectation $U_s^2$.
Since $u$ and $v$ are derivatives of $\psi$, they are linear in $\boldsymbol{\theta}$, so each velocity measurement adds two rows to $H$: $\mathbf{h}_u(\mathbf{p}_n)^{\top}$, whose entries are 1 for $U_0$ and $\partial\psi_i/\partial y$ at $\mathbf{p}_n$ for $A_i$, and $\mathbf{h}_v(\mathbf{p}_n)^{\top}$, whose entries are 0 and $-\partial\psi_i/\partial x$ at $\mathbf{p}_n$; and $R = \sigma_u^2 I$. 
The posterior mean $\boldsymbol{\mu}$ and covariance $\Sigma$ are updated after each measurement. 
The estimated velocity and its variance at any point $\mathbf{x}$ are:
\begin{equation}
\hat{u}(\mathbf{x}) = \mathbf{h}_u(\mathbf{x})^{\top}\boldsymbol{\mu}, \quad
\operatorname{Var}\big(u(\mathbf{x})\big) = \mathbf{h}_u(\mathbf{x})^{\top}\,\Sigma\,\mathbf{h}_u(\mathbf{x}),
\label{eq:predict}
\end{equation}
and likewise for $v$ with $\mathbf{h}_v$.
\subsection{Release estimator}\label{sec:relfilter}
Because the release times and entry points are unknown, the release estimator divides time into slots of length $T_s$, with slot $\ell$ being the interval $[\ell T_s, (\ell+1) T_s)$, and places $J$ candidate entry points $\bar{y}_j$ evenly across the source region. 
The unknowns $q_{\ell j}$, stacked in the release history $\mathbf{q}$, are the amounts released in slot $\ell$ at $\bar{y}_j$; $q_{\ell j} = 1$ is a release with the profile of \eqref{eq:release} at $\bar{y}_j$ that lasts the whole slot. 
For each $j$, the finite-volume solver of \eqref{eq:transport} runs once from zero concentration, with a unit release at $\bar{y}_j$ during $[0, T_s)$, under the mean currents of \eqref{eq:predict}, and outputs that release's plume $g_j(\mathbf{x}, \tau)$. 
Because the currents are steady, a unit release at $\bar{y}_j$ in slot $\ell$ produces the plume $g_j(\mathbf{x}, t - \ell T_s)$ (zero before the slot starts), so one solver run per candidate entry point covers every slot, and by linearity
\begin{equation}
c(\mathbf{x}, t) \approx \sum_{\ell}\sum_{j=1}^{J} q_{\ell j}\, g_j(\mathbf{x},\, t - \ell T_s),
\label{eq:superpose}
\end{equation}
which is approximate where plumes overlap, because the solver's slope limiter is nonlinear.
Equation~\eqref{eq:superpose} is linear in $\mathbf{q}$, so each concentration measurement adds the row $\mathbf{g}(\mathbf{p}_n, t_n)^{\top}$ to $H$, where $\mathbf{g}(\mathbf{x}, t)$ stacks the plumes $g_j(\mathbf{x}, t - \ell T_s)$ over all $\ell$ and $j$, and $R = \hat{\sigma}_c^2 I$, with $\hat{\sigma}_c$ the assumed standard deviation of the concentration noise. 
Under the prior, the $q_{\ell j}$ are independent, each with mean and variance $\lambda T_s / J$, those of the Poisson number of releases per slot and candidate entry point; this Gaussian approximation allows small negative amounts. 
The posterior mean $\boldsymbol{\mu}_{\mathbf{q}}$ and covariance $\Sigma_{\mathbf{q}}$ are recomputed from all concentration measurements under the latest mean currents. 
The estimated concentration and its variance are:
\begin{equation}
\begin{aligned}
&\hat{c}(\mathbf{x}, \tau \mid t) = \mathbf{g}(\mathbf{x}, \tau)^{\top}\boldsymbol{\mu}_{\mathbf{q}},\\
&\operatorname{Var}\big(c(\mathbf{x}, \tau)\big) = \mathbf{g}(\mathbf{x}, \tau)^{\top}\,\Sigma_{\mathbf{q}}\,\mathbf{g}(\mathbf{x}, \tau),
\end{aligned}
\label{eq:cpredict}
\end{equation}
where $\tau = t$ or $t + T_f$; slots after $t$ keep their prior, so the forecast, the estimate at $t + T_f$, includes the releases expected at rate $\lambda$.
\subsection{Unified target}\label{sec:target}
The score $E$ measures the pollutant map's error; for a Gaussian posterior, the expected squared error of $\hat{c}$ is the variance of $c$. 
We tile the channel with square boxes, with centers $\mathcal{B}$, and value each box $b$ by the expected decrease in the variance of $c$, summed over $\mathcal{B}$ and over the times $t$ and $t + T_f$, that one measurement at $b$ would bring, as a proxy for the decrease in $E$. 
With 50~m boxes, the $40 \times 20$ box centers match the controller's $40 \times 20$ basis functions (Sec.~\ref{sec:control}), so the target coefficients represent the box values exactly, and the sums over pairs of boxes below remain computationally tractable. 
A measurement at $b$ reduces the variance of the release history $\mathbf{q}$ through its concentration, and its velocity reduces the variance of the currents that carry every predicted plume. 
Both decreases are in the same unit, so they are added with no weight to tune. 
The sum approximates the decrease from measuring both together, because their information can overlap:
\begin{equation}
\Delta(b) = \Delta_{\mathrm{rel}}(b) + \Delta_{\mathrm{cur}}(b), \quad
\phi_U(b) = \frac{\Delta(b)}{\sum_{b'' \in \mathcal{B}} \Delta(b'')},
\label{eq:unified}
\end{equation}
where $\phi_U$ is uniform if $\Delta$ is zero everywhere. 
For jointly Gaussian quantities $z$ and $\eta$, one prospective measurement $\tilde{\eta} = \eta + \varepsilon$, with $\varepsilon \sim \mathcal{N}(0, \sigma^2)$, decreases the variance of $z$ by $\operatorname{Cov}(z, \eta)^2 / (\operatorname{Var}(\eta) + \sigma^2)$~\cite{bishop2006pattern}. 
The release term applies this to every $z = c(b', \tau)$, with $\eta = c(b, t)$, and is computed exactly from $\Sigma_{\mathbf{q}}$ under the mean currents:
\begin{equation}
\Delta_{\mathrm{rel}}(b) = \sum_{b' \in \mathcal{B}} \sum_{\tau}
\frac{\operatorname{Cov}\big(c(b', \tau),\, c(b, t)\big)^2}{\operatorname{Var}\big(c(b, t)\big) + \hat{\sigma}_c^2},
\label{eq:drel}
\end{equation}
where $\tau \in \{t, t + T_f\}$ and $\operatorname{Cov}\big(c(b', \tau), c(b, t)\big) = \mathbf{g}(b', \tau)^{\top}\Sigma_{\mathbf{q}}\,\mathbf{g}(b, t)$, as in \eqref{eq:cpredict}. 
The current term uses the same $z$, with $\eta$ each velocity component at $b$, treated as a separate measurement. 
The concentration $c$ depends nonlinearly on the currents, so this covariance has no closed form; we estimate it from $M$ draws of the currents $\boldsymbol{\theta}^{(m)} \sim \mathcal{N}(\boldsymbol{\mu}, \Sigma)$. 
For each draw, the release estimate is recomputed from all concentration measurements under that draw's currents, giving the mean concentration $\bar{c}^{(m)}$:
\begin{equation}
\Delta_{\mathrm{cur}}(b) = \sum_{b' \in \mathcal{B}} \sum_{\tau} \sum_{\xi \in \{u, v\}}
\frac{\widehat{\operatorname{Cov}}\big(\bar{c}^{(m)}(b', \tau),\, \xi^{(m)}(b)\big)^2}{\operatorname{Var}\big(\xi(b)\big) + \sigma_u^2},
\label{eq:dcur}
\end{equation}
where $\widehat{\operatorname{Cov}}$ is the empirical covariance over the $M$ draws (with divisor $M-1$), $\xi^{(m)}(b)$ is draw $m$'s velocity component at $b$, and $\operatorname{Var}\big(\xi(b)\big)$ is computed exactly from \eqref{eq:predict}. 
Because $M$ is small, the square of an empirical covariance $\hat{C}$ is biased upward. 
We replace each $\hat{C}^2$ in \eqref{eq:dcur} by $\big((M-1)\hat{C}^2 - \hat{s}_c^2 \operatorname{Var}(\xi(b))\big)/M$, where $\hat{s}_c^2$ is the empirical variance of $\bar{c}^{(m)}(b', \tau)$ over the draws; this is unbiased for jointly Gaussian quantities. 
The resulting $\Delta_{\mathrm{cur}}(b)$ is clipped at 0. 
The release term is recomputed every 10 measurements and the current term, which needs $M$ re-estimates of the release history, every 30; we call each recomputation a refresh, and $\phi_U$ is recomputed at every refresh.
Measured concentrations enter $\Delta_{\mathrm{cur}}$ through $\bar{c}^{(m)}$, so their values also change the path.
\subsection{Controller}\label{sec:control}
The robot runs \SMCU: Spectral Multiscale Coverage (SMC)~\cite{mathew2011metrics} on the Unified target $\phi_U$. 
SMC steers the robot to decrease the ergodic metric $\Phi = \sum_{\mathbf{k}} \Lambda_{\mathbf{k}} (\gamma_{\mathbf{k}} - \phi_{\mathbf{k}})^2$, which is the mismatch between the distribution of the measurement positions along the robot's path and the target distribution~\cite{mathew2011metrics}. 
Here $\gamma_{\mathbf{k}}$ is the average over the measurement positions of the cosine basis function $f_{\mathbf{k}}(\mathbf{x}) \propto \cos(k_1 x)\cos(k_2 y)$, scaled to unit norm, where $\mathbf{k} = (k_1, k_2)$, $k_1 = K_1\pi/L_x$ and $k_2 = K_2\pi/L_y$, for integers $K_1 = 0, \dots, 39$ and $K_2 = 0, \dots, 19$; $\phi_{\mathbf{k}}$ is the corresponding coefficient of the target distribution; and $\Lambda_{\mathbf{k}} = (1 + K_1^2 + K_2^2)^{-3/2}$ gives coarse basis functions more influence than fine ones, as in~\cite{abraham2018decentralized}. 
With one step per measurement, the robot moves at its maximum speed $V$ in the direction that decreases $\Phi$ fastest over a short horizon~\cite{mathew2011metrics}:
\begin{equation}
\begin{aligned}
&\phi_{\mathbf{k}} = \sum_{b \in \mathcal{B}} \phi_U(b)\, f_{\mathbf{k}}(b), \quad
S_{\mathbf{k}}(n) = \sum_{i=0}^{n} f_{\mathbf{k}}(\mathbf{p}_i) - (n+1)\,\phi_{\mathbf{k}},\\
&\mathbf{B}_n = \sum_{\mathbf{k}} \Lambda_{\mathbf{k}}\, S_{\mathbf{k}}(n)\,\nabla f_{\mathbf{k}}(\mathbf{p}_n),\\
&\mathbf{p}_{n+1} = \Pi_d\Big(\mathbf{p}_n - V\Delta t\, \frac{\mathbf{B}_n}{\|\mathbf{B}_n\|}\Big),
\end{aligned}
\label{eq:smcdisc}
\end{equation}
where $S_{\mathbf{k}}(n) = (n+1)(\gamma_{\mathbf{k}} - \phi_{\mathbf{k}})$ is the accumulated mismatch in coefficient $\mathbf{k}$, and $\Pi_d$ clips the position so that it stays at least $d$ from the channel's edges: on an edge, the gradient of every basis function normal to the edge is zero, so $\mathbf{B}$ cannot steer the robot away from it, and at the corners $\mathbf{B}$ vanishes. 
If $\mathbf{B}_n$ vanishes, or the clipped step is shorter than 1~m, the robot takes one step of $V\Delta t$ toward the channel's center. 
The target coefficients $\phi_{\mathbf{k}}$ are recomputed whenever $\phi_U$ is recomputed (Sec.~\ref{sec:target}), while $S_{\mathbf{k}}$ retains the coverage accumulated so far.

In summary, each velocity measurement updates the current estimator, and the release estimator recomputes the pollutant map from the concentration measurements under the latest mean currents.
At each refresh, the release and current terms are summed into the target with no weight to tune.
SMC then takes one step per measurement to reduce the mismatch with the latest target.

\section{Experiments and Results}\label{sec:results}
\subsection{Setup}
\textit{Environments.}
Each mission pairs a seed with one of three current types, each with stream function $\psi = U_0\, y + \psi_{\mathrm{sw}}$, with $U_0$ drawn per seed: (i) \emph{eddies}: $\psi_{\mathrm{sw}}$ is the sum of four Gaussian functions with radii drawn from 100--200~m, random centers and random directions of rotation, multiplied by $\sin(\pi y/L_y)$; (ii) \emph{random}: $\psi_{\mathrm{sw}}$ is the sum of six plane waves with wavelengths drawn from 600--1500~m and random directions and phases, multiplied by $4y(L_y - y)/L_y^2$; (iii) \emph{straight}: $\psi_{\mathrm{sw}} = 0$.
In the eddies and random types, $\psi_{\mathrm{sw}}$ is tapered to zero within 200~m of the inflow and outflow by a raised cosine and scaled so that the fastest speed it induces is $1.5\, U_0$, so the current can stop or reverse locally.
Releases follow Sec.~\ref{sec:setup}, about 12 per mission, each at an entry point drawn uniformly across the source region rather than at one of the release estimator's $J$ candidate entry points. 
The true concentration is computed by solving \eqref{eq:transport} on a 10~m grid, the truth grid. 
The three missions of a seed share $U_0$ and the releases, and all planners receive the same measurement noise.
Table~\ref{tab:parameters} lists the simulation and method parameters.

\textit{Estimators.}
The release estimator computes its plumes $g_j$ on a 20~m grid, and the $M$ re-estimates for $\Delta_{\mathrm{cur}}$ use a 40~m grid, both coarser than the truth grid; the release estimator also assumes a concentration noise standard deviation $\hat{\sigma}_c$ twice the true $\sigma_c$. 
All planners use the same two estimators and the same scoring.

\textit{Baselines.}
\emph{BP} is a boustrophedon path: parallel straight paths (legs) across the channel, 62.5~m apart, traversed in alternating directions. 
Its 32 legs fit the measurement budget: 714 of 720 measurements cover the channel once, and the last 6 begin a second pass.
\emph{SW-180} (sweep then watch) is a hand-tuned method that runs a boustrophedon path fitted to its first 180 measurements (6 legs), then moves repeatedly between $(250, 350)$ and $(250, 650)$~m, a line across the channel 250~m downstream of the inflow that spans the source region with 50~m on each side. 
\emph{GV} (greedy on current variance) moves, after each measurement, toward the point with the largest $\operatorname{Var}(u) + \operatorname{Var}(v)$ from \eqref{eq:predict} among the points of a 25~m lattice within 100~m of the robot. 
\emph{G-U} (greedy on the unified target) applies the same rule to \SMCU's target $\phi_U$. 
\emph{SMC-S} (hand-tuned split) runs the SMC of Sec.~\ref{sec:control} on a weighted mix of two targets, $(1 - w)\,\phi_{\mathrm{vel}} + w\,\phi_{\mathrm{rel}}$: $\phi_{\mathrm{vel}}$ is the variance of the currents $\operatorname{Var}(u) + \operatorname{Var}(v)$ and $\phi_{\mathrm{rel}}$ is the release term $\Delta_{\mathrm{rel}}$, each normalized to sum to 1 over $\mathcal{B}$. 
The weight $w = 1 - \mathcal{V}(t)/\mathcal{V}(0)$ is the fraction of the initial variance of the currents $\mathcal{V}(0)$, summed over $\mathcal{B}$, removed so far, so the target starts on the currents and shifts toward the releases. 
This schedule was selected over fixed $w = 0.5$ and $0.8$ on the tuning seeds.

\textit{Scoring.}
$E$ in \eqref{eq:score} is computed on $G$, the 20{,}000 centers of the truth grid, at checkpoints every 30 measurements: $\overline{\mathrm{RMSE}}_{\mathrm{now}}$ averages over the checkpoints at measurements 60--720 and $\overline{\mathrm{RMSE}}_{\mathrm{fc}}$ over those at 60--660, whose forecasts end by measurement 720. 
All tuning was done on seeds 100--119.
The results come from held-out seeds 2000--2029, one mission per current type, so 90 missions per planner. 
We compare \SMCU with each baseline by the geometric mean, over missions, of the ratio of \SMCU's $E$ to the baseline's, with a 95\% bootstrap interval from 10{,}000 resamples of the seeds (when pooled, a seed's three missions are resampled together), and count the missions in which \SMCU's error $E$ is lower (wins).
\SMCU matches SMC-S when the pooled interval lies within 0.97--1.03, a 3\% equivalence band that we fixed before examining the held-out results. 
Secondary results use the two terms of $E$ separately and three 2-h bands (checkpoints at measurements 60--240, 270--480 and 510--720).

\begin{table}[t]
\caption{Simulation and method parameters}
\label{tab:parameters}
\centering
\footnotesize
\setlength{\tabcolsep}{3pt}
\begin{tabular}{@{}ll|ll@{}}
\hline
Channel $L_x \times L_y$ & 2~km $\times$ 1~km & $D$ & 1~m$^2$/s \\
$U_0$ (per seed) & $\mathcal{U}(0.20, 0.30)$~m/s & $\lambda$ & 2~h$^{-1}$ \\
$[y_a, y_b]$ & $[400, 600]$~m & $T_p$, $\sigma_y$, $c_0$ & 5~min, 50~m, 1 \\
$V$, $\Delta t$ & 1.5~m/s, 30~s & $N$ & 720 (6~h) \\
Start & $(200, 500)$~m & $\sigma_u$ & 0.01~m/s \\
$\sigma_c$ / $\hat{\sigma}_c$ & 0.01 / 0.02 & $\bar{U}_0$, $\sigma_0$ & 0.25, 0.05~m/s \\
$U_s$, $s$ & 0.125~m/s, 2 & $T_s$, $J$ & 5~min, 5 \\
$T_f$ & 30~min & Box size & 50~m ($|\mathcal{B}| = 800$) \\
$M$ & 16 & $d$ & 25~m \\
\hline
\end{tabular}
\end{table}

\subsection{Results}
\textit{Overall.}
Pooled over 90 held-out missions, \SMCU clearly outperforms BP, GV, G-U and SW-180, with a lower $E$ than each of them in every current type (Table~\ref{tab:results}).
It matches the hand-tuned split SMC-S, $\times 1.007$ (0.986--1.027; lower in 41 of 90). 
However, compared to SMC-S, \SMCU does not require a hand-tuned weight, avoiding the need to retune a mixing weight in more complex environments.
Its advantage over SW-180 is concentrated in the first 2-h band, most of which SW-180 spends on its sweep ($\times 0.784$, 0.759--0.809). 
With the same target, \SMCU's error is 20.6\% lower than the greedy G-U's ($\times 0.794$, 0.775--0.815), so the controller, and not only the target, contributes to \SMCU's lower error. 
For scale, BP's median $E$ is 0.040, relative to the peak inflow concentration $c_0 = 1$.

\begin{figure}[t]\centering
\includegraphics[width=\columnwidth]{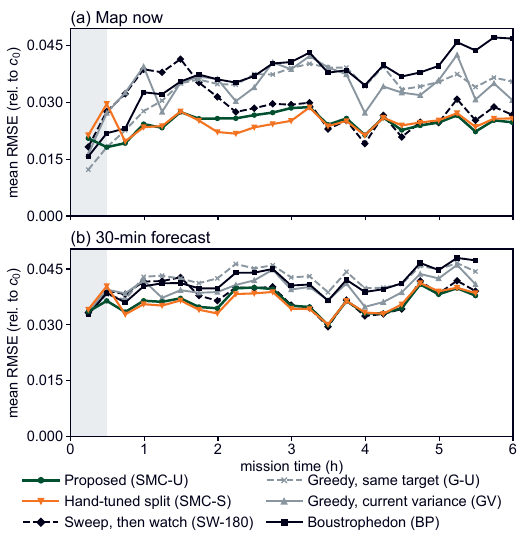}
\caption{
Mean RMSE of the concentration estimate over $G$ across 90 held-out missions (30 per current type), every 15~min: (a) the map now; (b) the 30-min forecast, plotted at the time it is made. 
Concentrations are relative to $c_0$; lower is better. 
The gray band, before measurement 60, is excluded from $E$.
}
\label{fig:curves}
\end{figure}

\textit{Map now and forecast.}
Against BP, \SMCU's error is 35.8\% lower on the map now, the estimate at $t$ ($\times 0.642$, 0.611--0.673), and 13.4\% lower on the forecast ($\times 0.866$, 0.852--0.880) (Fig.~\ref{fig:curves}). 
The forecast includes releases that have not yet started, which no path can observe.

\begin{table}[t]
\caption{\SMCU's error $E$ relative to each baseline}
\label{tab:results}
\centering
\footnotesize
\setlength{\tabcolsep}{3pt}
\begin{tabular}{@{}lccccc@{}}
\hline
& \multicolumn{2}{c}{Pooled (90 missions)} & \multicolumn{3}{c}{Per current type (30 each)} \\
\SMCU vs. & Ratio (95\% interval) & Wins & Eddies & Random & Straight \\
\hline
SMC-S  & 1.007 (0.986--1.027) & 41 & 1.038 & 1.002 & 0.981 \\
SW-180 & 0.911 (0.884--0.937) & 74 & 0.933 & 0.877 & 0.924 \\
G-U    & 0.794 (0.775--0.815) & 86 & 0.756 & 0.734 & 0.903 \\
GV     & 0.808 (0.786--0.830) & 90 & 0.815 & 0.829 & 0.780 \\
BP     & 0.761 (0.740--0.782) & 90 & 0.759 & 0.761 & 0.763 \\
\hline
\end{tabular}
\par\vspace{2pt}
\parbox{\columnwidth}{\scriptsize Geometric mean, over the same held-out missions, of the ratio of \SMCU's $E$ to the baseline's; below 1 favors \SMCU.}
\end{table}

\section{Discussion and Limitations}\label{sec:discussion}
\textit{Matching the hand-tuned split.}
\SMCU matches SMC-S within the 3\% equivalence band (Sec.~\ref{sec:results}), with no current--release mixing weight to tune. 
The match averages over two differences: \SMCU's error is 3.8\% higher in eddies and 5.0\% higher in the middle 2-h band, hours 2--4 ($\times 1.050$, 1.018--1.086).
A possible explanation is how early each planner's target shifts from the currents to the releases: the current term's share of \SMCU's target, $\sum_b \Delta_{\mathrm{cur}}(b) / \sum_b \Delta(b)$, decreases from 1 to about 0.2 within 10~min, while SMC-S's current weight $1-w$ is still 0.61 at 15~min and 0.26 at 1~h, and in eddies the error of \SMCU's estimated currents, averaged over the mission, is also higher ($\times 0.759$ BP's, against $\times 0.695$ for SMC-S).
Despite the similar performance between \SMCU and SMC-S, our proposed \SMCU still exhibits the advantage of not relying on hand-tuned weights, which are much harder to tune in more complex, realistic environments.

\textit{Computational cost.}
\SMCU's current term re-estimates the release history under each of the $M$ draws, with $J$ solver runs per draw, every 30 measurements, so its median run time is 500~s per 6-h mission against SMC-S's 229~s (on an AMD Ryzen~9 9900X shared by six missions; about 0.7~s per 30-s interval), and in 12 of 90 missions at least one refresh exceeded the 30~s between measurements (up to 39~s). 
The simulation treats planning as instantaneous: each command takes effect at the measurement it follows. 
On a robot, the refresh would run while the robot moves on its previous target, so each new target would arrive later by the refresh time, and its $M$ independent re-estimates can run in parallel. 
We consider this cost worthwhile because SMC-S's schedule had to be selected on the tuning seeds using the true concentration, which a robot in the field does not have. 
\SMCU removes that calibration by valuing velocity and concentration measurements in units of concentration variance. 
Testing \SMCU with more uncertain inputs is future work.

\textit{Limitations.}
The method was evaluated in simulation only: steady 2-D currents, no tides or wind, and a robot unaffected by the currents, with 30 seeds per current type, so the intervals describe consistency across simulated missions, not field performance. 
The source region and the release rate, duration, and profile were known; only the release times and entry points were unknown, and locating the source is future work. 
The estimators use the same transport equation that generates the true concentration, on coarser grids; real currents will depart further from the estimators' assumptions. 
The release estimator uses the mean currents, so the variance of its concentration estimate omits the currents' variance and is too small. 

\section{Conclusion}\label{sec:conclusion}
This paper studied how a robot can map a pollutant now and 30~min ahead when the currents carrying it are unknown and releases come at unknown times. 
The robot values each location by the expected decrease in the pollutant map's variance that a velocity and concentration measurement there would bring, and distributes its measurements with dynamic ergodic control. 
In 90 simulated held-out missions, this planner, \SMCU, had lower error than a boustrophedon path, two greedy planners, and a sweep-then-watch baseline. 
Pooled over the three current types, it matched SMC-S, the same controller with a hand-tuned split of its target, with no weight to tune. 
This is important because SMC-S's tuning requires the true concentration, which is only available in the simulation environment. 
Future work will test whether the earlier shift of \SMCU's target from the currents to the releases explains its higher error in eddies and in hours 2--4, and study environments with more uncertain inputs, such as several source regions and time-varying currents, where a hand-tuned split would need several weights.

\section*{Acknowledgment}

Claude (Anthropic) was used for text editing while preparing this manuscript. 

\bibliographystyle{IEEEtran}
\bibliography{references}

\vspace{5em}
\end{document}